\pdfoutput=1
\documentclass{article}
\usepackage{ijcai27}

\usepackage{times}
\usepackage{soul}
\usepackage{url}
\usepackage[hidelinks]{hyperref}
\usepackage[utf8]{inputenc}
\usepackage[small]{caption}
\usepackage{graphicx}
\usepackage{amsmath}
\usepackage{amsthm}
\usepackage{booktabs}
\usepackage{tabularx}

\newcommand{\citet}[1]{\citeauthor{#1}~\shortcite{#1}}

\newcommand{\citep}[1]{\cite{#1}}

\ifdefined
\fi

\title{From Passive Observation to Natural Conversation\\with a Multimodal fMRI Foundation Model}

\author{
Ricardo Santana$^1$\and
Ekaterina Torubarova$^1$\and
Julia Udden$^2$\and
Andre Pereira$^1$
\affiliations
$^1$KTH Royal Institute of Technology\\
$^2$Stockholm University
\emails
\{crsa, ekator, atap\}@kth.se,
julia.udden@psychology.su.se
}

\begin{document}
\pagestyle{plain}

\makeatletter
\g@addto@macro\@maketitle{%
  \vspace{0.5em}
  \begin{minipage}[b]{0.42\textwidth}
    \centering
    \includegraphics[width=\linewidth]{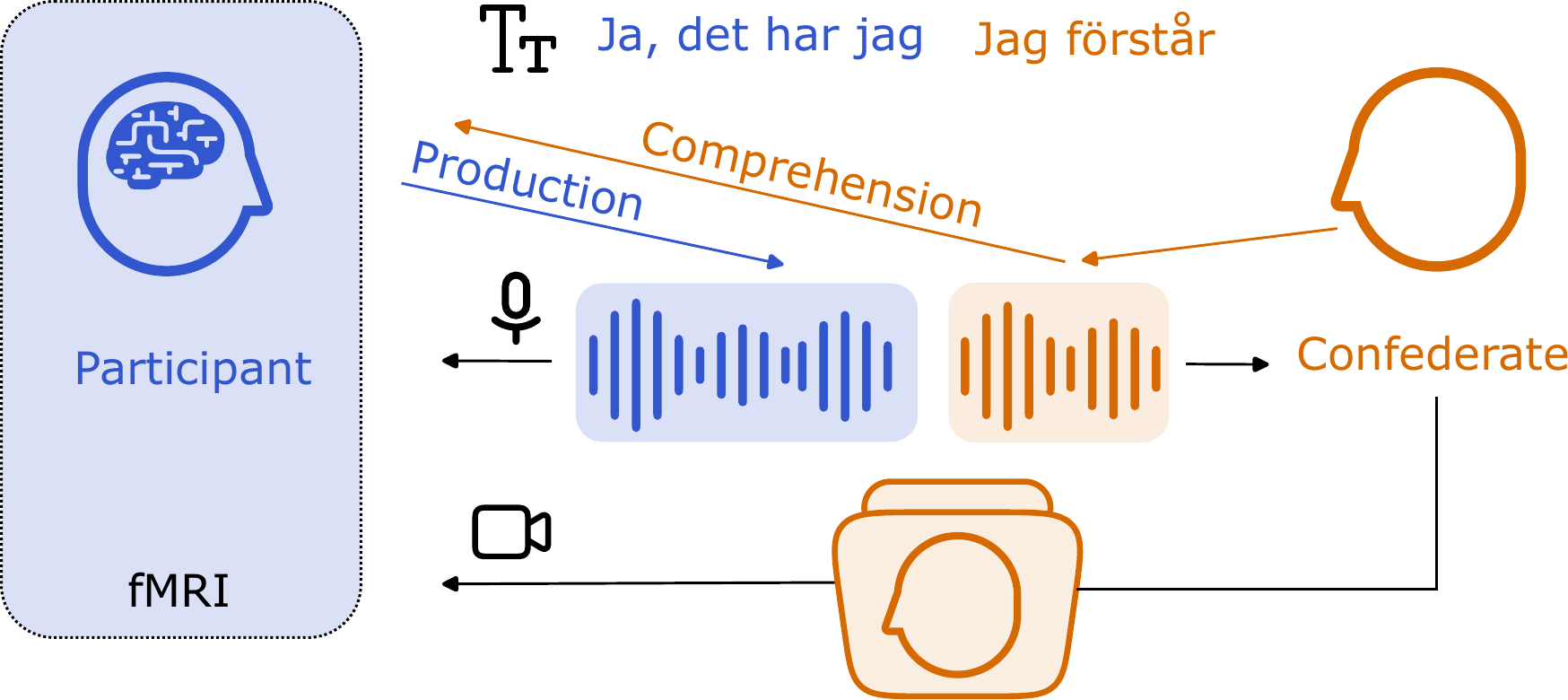}\\
    (a) Experimental setup.
  \end{minipage}\hfill
  \begin{minipage}[b]{0.55\textwidth}
    \centering
    \includegraphics[width=\linewidth]{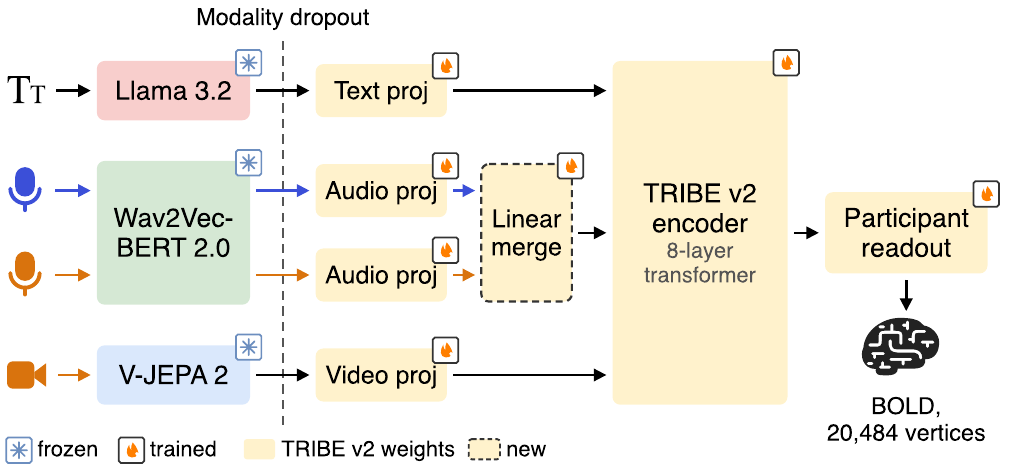}\\
    (b) Model architecture.
  \end{minipage}
  \vspace{0.3em}
  \captionof{figure}{Overview of the experimental setup and the adapted TRIBE v2 architecture.
\textbf{(a)}~The participant communicates with a confederate through bidirectional audio and unidirectional confederate-to-participant video.
\textbf{(b)}~Text, dual-speaker audio (Wav2Vec-BERT 2.0; participant blue, confederate orange, as in (a)), and video embeddings from frozen extractors are projected and fused before TRIBE v2's temporal encoder and participant-conditional readout. Projectors, trunk, and readout are loaded from TRIBE v2 and fine-tuned; the audio merge layer is newly initialized.}
  \label{fig:method_overview}
  \vspace{1em}
}
\makeatother

\maketitle

\begin{abstract}
In live conversation, people alternate between listening and speaking, and what they say influences what they hear next. 
Whole-brain fMRI foundation models, however, are pretrained and evaluated almost exclusively on passive perception. 
We test whether such a model transfers to live dialogue by adapting TRIBE v2 to a dataset of unscripted participant--confederate conversations, with separate audio streams for the two speakers. 
Given the same text, audio, and video features, the adapted model predicts held-out BOLD $17\%$ better than a participant-specific ridge encoder ($r=0.187$ vs.\ $0.160$), a gain that depends on both pretrained initialization and fine-tuning the shared trunk.
The adapted model transfers zero-shot to an independent conversational corpus ($r=0.100$ vs.\ $0.018$ for raw TRIBE v2) and is a better initialization for fine-tuning there, on measured and motion-denoised targets alike. 
To separate stimulus content from temporal turn structure, we compare against the same architecture given only the sequence of speaking, listening, overlap, and silence states.
Turn structure alone already outperforms every linear encoder, including ridge given the same 100\,s context.
Beyond turn structure, stimulus features still improve our model on both corpora, and on NeuroEngage the margin grows after motion denoising.
These results show that pretraining on passive perception transfers to live dialogue, and that conversational brain encoders should be benchmarked against turn-structure baselines, on motion-denoised as well as measured targets.
\end{abstract}

\section{Introduction}
Functional magnetic resonance imaging (fMRI) encoding models predict the blood-oxygen-level-dependent (BOLD) response at each brain location from time-aligned stimulus features. 
They have moved from linear to nonlinear architectures and from single modalities to joint audiovisual and linguistic input \cite{huth2016natural,antonello2023scaling,d2025tribe,d2026foundation}, almost always on passive perception of films or narratives.

Conversation is a ubiquitous but understudied multimodal setting, crucially different from passive perception. Partners alternate rapidly between listening and speaking, often overlapping \cite{levinson2015timing}, while integrating linguistic, acoustic, and nonverbal signals from each other. 
Interactive paradigms engage processes that passive observation does not fully capture \cite{schilbach2013toward,redcay2019using,hamilton2020revolution}, and it remains open whether fMRI encoding models pretrained on passive perception transfer to interaction.

Conversation also complicates evaluation through three confounds. 
First is \emph{speaker state}: production, comprehension, overlap, and silence elicit distinct, distributed activity patterns, and the transitions between them carry their own neural signatures \cite{menenti2011shared,silbert2014coupled,giglio2022commonalities,arvidsson2024conversational,bogels2017brain}. 
A model can therefore score well simply by tracking who is speaking rather than what is said or seen. 
Second is \emph{head motion}: speaking moves the head, and the resulting artifacts are time-locked to speech, so they can be mistaken for speech-related neural signal. 
Third is \emph{task schedule}: if a session follows fixed-length blocks, as is common in controlled lab designs, time since block onset is itself predictive. 

Linear conversational studies control for these confounds by regressing turn-taking and motion out of BOLD, by giving speaking and listening separate feature sets or scoring them separately, and by comparing against control models \cite{zada2026linguistic,yamashita2025conversational}. 
We keep separate scoring and give each speaker's audio its own input stream. 
Regressing turn indicators out of BOLD, however, removes only their linear effect, which a nonlinear model can still exploit and credit to the stimuli. We instead compare models of the same nonlinear architecture given state alone or state alongside the stimuli. 
Motion cannot be handled this way: its parameters are estimated from the BOLD images being predicted and would leak the target as input, so we regress it out linearly and report two denoised targets alongside the measured one (Section~\ref{sec:data}). 
For task schedule, we measure what a model predicts from time since block onset alone (Section~\ref{sec:controls}).

The present work asks two questions: whether a foundation model pretrained on passive perception transfers to live dialogue once adapted, and whether it then predicts conversational fMRI beyond what turn structure alone explains. 
We adapt the TRIBE v2 model \cite{d2026foundation} to the NeuroEngage dataset \cite{torubarova2025neuroengage} and test cross-corpus transfer on an independent dataset \cite{rauchbauer2020multimodal} (``Rauchbauer''). Our contributions are threefold:
\begin{enumerate}
\item \textbf{Transfer of passive pretraining to live dialogue.} Given the same features, the adapted model predicts held-out BOLD $17\%$ better than a participant-specific ridge encoder, with pretrained initialization and a fine-tuned shared trunk accounting for most of the gain. 
It predicts a second corpus zero-shot far better than raw TRIBE v2 and is a better initialization for fine-tuning there.
\item \textbf{A nonlinear speaker-state baseline for conversational encoding.} The same architecture given only who is speaking and when outperforms every ridge encoder, both at the standard 9\,s window and at TRIBE's 100\,s context, and at neither window do stimulus features improve ridge beyond state. Conversational encoders should be benchmarked against such state baselines.
\item \textbf{Stimulus gains beyond speaker state, on both corpora.} Against separately fitted and nested state models, and under task-schedule and motion-denoising controls, stimulus features add reliably on NeuroEngage and, after fine-tuning, on Rauchbauer. 
\end{enumerate}

\section{Related Work}

\paragraph{Perceptual encoding models.} Encoding models progressed from linear maps of word meaning and narrative features \cite{mitchell2008predicting,wehbe2014simultaneously,huth2016natural} to pretrained language and speech representations whose accuracy scales with model size and data \cite{antonello2023scaling,millet2022toward,vaidya2022self}. 
The Algonauts 2025 challenge formalized whole-brain prediction from movies \cite{gifford2024algonauts,scotti2025insights}. 
The winner, TRIBE, fuses text, audio, and video through a temporal transformer \cite{d2025tribe}, and other entries explored alternative fusion approaches \cite{schad2025vibe,eren2025multimodal,villanueva2025predicting}. 
Multimodal representations explain variance beyond their parts \cite{oota2025multi,tang2023brain}, and foundation-scale successors emphasize fusion, personalization, and scale \cite{d2026foundation,gokce2026mirage,dong2026brain}. 
However, most of these approaches are trained and evaluated exclusively on passive perception.

\paragraph{Neural dynamics of conversation.} Production and comprehension partially share lexical, semantic, and syntactic resources, but also show distinct asymmetries \cite{menenti2011shared,segaert2012shared,silbert2014coupled,giglio2022commonalities,arvidsson2024conversational}.
Listeners plan responses while still comprehending \cite{levinson2015timing,bogels2017brain,bogels2020neural,kuhlen2017brains}. 
Speaker--listener coupling tracks acoustic and linguistic properties \cite{stephens2010speaker,li2024speaker}, and intracranial recordings show state-dependent dynamics across speaking, listening, and their transitions \cite{cai2025natural}. 
Conversational state can therefore be a strong predictor of cortical activity.

\paragraph{Conversational encoding and its controls.} Pretrained speech and language embeddings predict neural activity during natural conversation in electrocorticography (ECoG) \cite{zada2024shared,goldstein2025unified} and fMRI \cite{zada2026linguistic,yamashita2025conversational}. 
These studies credit stimulus features against turn structure with linear methods. 
\citet{zada2026linguistic} remove turn-taking and nuisance regressors from BOLD and credit language-model embeddings with the variance they add over nested task, acoustic, and articulatory bands, scoring production and comprehension separately. 
\citet{yamashita2025conversational} fit production and comprehension embeddings to residuals after removing a control model that preserves when each party speaks but not what is said. 
Both studies establish that linguistic content predicts conversational BOLD signal beyond turn timing, using linear models and speech-derived features. 
Our question is complementary: whether multimodal stimulus gains, including the partner's video, persist against a nonlinear state model of the same architecture as the stimulus model. 
\citet{hmamouche2024interpretable} model multimodal behavior, including video, on the Rauchbauer corpus, but predict binarized activity in a few regions rather than continuous whole-brain responses.

\section{Data}
\label{sec:data}

To our knowledge, only two datasets combine fMRI during natural conversation with audio, text, and video: NeuroEngage \cite{torubarova2025neuroengage} and Rauchbauer \cite{rauchbauer2020multimodal}. 
Both place the participant in the scanner (Figure~\ref{fig:method_overview}a), connected to a confederate by bidirectional audio and unidirectional confederate-to-participant video. 
Both include a human--robot condition, but here we use only their human--human conditions (Table~\ref{tab:corpora}). NeuroEngage (Swedish) has 26 participants discussing ethical dilemmas in three 10-minute conversations each; Rauchbauer (French) has 25 participants inferring the message of advertisement images in twelve 1-minute conversations each.
In Rauchbauer, turns alternate about twice as often and last half as long as in NeuroEngage, but involve more silence.

\begin{table}[t]
\centering
\caption{Human--human conditions of the two corpora. Statistics are mean $\pm$ SD across participants; time shares are percentages of conversation time.}
\label{tab:corpora}
\small
\begin{tabular}{lcc}
\toprule
 & NeuroEngage & Rauchbauer \\
\midrule
Language & Swedish & French \\
Participants & 26 & 25 \\
Conversations & $3\times10$\,min & $12\times1$\,min \\
Runs / blocks available & 78 & 297 \\
Data per participant (min) & 30 & $11.9\pm0.6$ \\
Turns per minute & $6.8\pm1.0$ & $12.6\pm1.5$ \\
Mean turn duration (s) & $7.0\pm1.4$ & $3.4\pm0.5$ \\
\midrule
\multicolumn{3}{l}{\textit{Share of time (\%)}} \\
\quad Participant Speaking & $46\pm8$ & $33\pm9$ \\
\quad Participant Listening & $31\pm6$ & $36\pm9$ \\
\quad Both Speakers Overlap & 8 & 6 \\
\quad Silence & 15 & 25 \\
\bottomrule
\end{tabular}
\end{table}

\paragraph{fMRI.} Data were preprocessed with fMRIPrep v21.0.1 \cite{esteban2019fmriprep}, projected to fsaverage5 with Neuralset \cite{king2026neuralset}, detrended and z-scored per run, and resampled from the $\approx1.2$\,s repetition time (TR) to 1\,s. 
The primary, \emph{measured} target carries no confound regression: in conversation, head motion is partly driven by speech, so regressing it out can also remove state-locked neural signal, and no single denoising strategy matches TRIBE v2's mixed pretraining data. 
We therefore refit every main comparison on two \emph{denoised} targets: \emph{6P}, six rigid-body motion parameters (x, y, z translations and rotations) plus a cosine high-pass (0.008\,Hz), and \emph{24P+CC}, 24 motion regressors (the six parameters, their derivatives, and the squares of both), five anatomical CompCor components, and the same high-pass. 
In both, timepoints with framewise displacement (FD) $>0.5$\,mm are excluded from the loss and from every metric.

\paragraph{Audio and text.} Conversations were separated into per-speaker tracks; in-bore audio was enhanced with Adobe Enhance Speech, and the Montreal Forced Aligner \cite{mcauliffe2017montreal} produced word timestamps. Text carries no speaker labels.

\section{Method}

\subsection{Setup and Evaluation}

Models map a window of stimulus features to the BOLD response at all $V=20{,}484$ vertices, with no vertex selection at any stage. 
All models consume the same frozen embeddings on a 2\,Hz grid: Llama-3.2-3B \cite{grattafiori2024llama} over a rolling 1024-word context, Wav2Vec-BERT 2.0 \cite{barrault2023seamless} on each speaker's audio in 60\,s chunks, and V-JEPA 2 \cite{assran2025v} on 4\,s video chunks. Features are downsampled to the 1\,s BOLD grid and targets carry a 5\,s hemodynamic offset, as in TRIBE \cite{d2026foundation}, to better align with multimodal features in time. 
Every TR carries a conversational state from the diarized transcripts (production, comprehension, overlap, or silence), assigned at stimulus time.

We use ten-fold cross-validation over runs, balanced across participants: every run is tested once, and every participant has training runs in every fold. Headline results therefore measure generalization to new conversations of participants seen in training.
We measure encoding accuracy as the Pearson $r$ between predicted and measured responses at each vertex. We Fisher-$z$ transform it and average over vertices, runs, folds, and seeds, giving one score per participant.
We score every model on all timepoints and separately on comprehension and production timepoints (Table~\ref{tab:main-results}).
All tests treat participants as the unit of inference and are conditional on the trained models. Model comparisons use a two-sided paired sign-flip permutation test (499{,}999 resamples), Holm-corrected within each family of related comparisons. Above-chance claims use a one-sided one-sample $t$-test. Maps apply the same tests at each vertex, with Benjamini--Hochberg FDR correction over tested cortex.
We report accuracies and their differences in $r$; differences marked $\Delta z$ are participant-level Fisher-$z$ differences, the scale on which all tests run.

\subsection{Adapting TRIBE v2 to Conversation}

TRIBE v2 (Figure~\ref{fig:method_overview}b) projects each modality to a shared width, concatenates them, passes 100-TR windows through an 8-layer transformer, and reads out vertices through a participant-conditional linear layer \cite{defossez2023decoding}. 
It was pretrained on over 1{,}000 hours of fMRI from 720 participants. 
We fine-tune its projectors, trunk, and readout from the checkpoint, while feature extractors stay frozen. A random-initialization arm tests the value of pretraining.

\paragraph{Dual audio.} TRIBE assumes one audio track and no notion of who is speaking. 
We embed participant and confederate audio separately (recorded on separate channels), pass each through its own copy of the pretrained audio projector, and merge the two by a newly initialized linear layer back to the width of the single audio slot. 
The ablated alternative mixes the two waveforms before extraction, as in TRIBE.

\paragraph{Training.} Models minimize a masked mean squared error,
\begin{equation}
\mathcal{L}=\frac{1}{|\mathcal{T}_m|\,V}\sum_{t\in\mathcal{T}_m}\lVert \mathbf{y}_t-\hat{\mathbf{y}}_t\rVert_2^2,
\end{equation}
where $\mathcal{T}_m$ holds the TRs that pass the FD mask and, for state-masked training, carry the trained state (comprehension, production, or all states). 
Inputs keep their full context; only the TRs that enter the loss change across conditions. 
Windows have stride 100 (no overlap). Rauchbauer blocks (60-TR) are zero-padded to one 100-TR window each, with padding unscored. 
Optimization follows TRIBE v2's defaults (Adam, learning rate $10^{-4}$, one-cycle schedule with 10\% warm-up, batch size 8, modality dropout 0.3), except that we train for up to 30 epochs instead of 15 and keep the checkpoint with the lowest validation loss. 
Validation loss is computed over all TRs, even for state-masked training, so that selection is comparable across conditions. 
Modality dropout zeroes whole input streams during training; we disable it for single-input models such as the state baselines, where it would blank the entire input.
The readout holds one row per participant plus a generic row trained by subject dropout ($p=0.1$), which serves zero-shot and unseen-participant prediction. 

\paragraph{Seeds.} All NeuroEngage conditions, including state-masked training, use three training seeds (33--35), as do the nested and schedule-only models on Rauchbauer (Section~\ref{sec:controls}).
For compute reasons, Rauchbauer transfer and the separately fitted Rauchbauer state models use one seed; the state comparison is replicated by the three-seed nested models.

\paragraph{Shared versus personal.} A \emph{frozen} variant trains only the participant readout and the audio merge. 
\emph{Unseen participants} are tested by five-fold leave-participants-out training scored through the generic readout.

\subsection{Linear Baselines}

Following conversational encoding practice \cite{zada2026linguistic,yamashita2025conversational}, we fit one ridge model per participant on that participant's non-test runs, scored on the same test runs. Features are expanded with finite-impulse-response (FIR) delays that, with the 5\,s offset, cover hemodynamic lags of 0--8\,s within each run, and the penalty is optimized per vertex \cite{la2022feature}. Ridge is fit on all non-test runs, including those TRIBE reserves for validation. We report single-penalty ridge; banded ridge (one penalty per band), tried in the nested state-plus-audio control, was slightly less accurate. Ridge is fit on each stream alone (text, video, participant audio, confederate audio), on both audio streams together, and on all four streams. Because TRIBE sees 100\,s of context and the ridge models above only 9\,s, the standard window in linear encoding, we also refit ridge with a 100\,s FIR window (delays $\pm50$\,s), so that both model families see the same context.

\begin{table*}[t]
\centering
\caption{Held-out encoding accuracy (mean vertexwise $r\pm$ SEM across participants). Eval corpus: $\bullet$~NeuroEngage ($n=26$), $\triangle$~Rauchbauer ($n=25$). Denoised columns refit on the 6P and 24P+CC targets (all timepoints). Stars give Holm-corrected paired sign-flip tests of each row against one comparator: \textsuperscript{\dag}rows 1--2, dual vs.\ merged audio at the same initialization; row 3, TRIBE vs.\ random initialization (merged audio); \textsuperscript{\ddag}state-masked vs.\ unified training in the matched state; \textsuperscript{\S}one-sided test against zero; our zero-shot model vs.\ raw TRIBE v2 zero-shot on the same corpus; generic vs.\ personal readout; our-init vs.\ TRIBE-init Rauchbauer training ($\triangle$), and vs.\ the original model on NeuroEngage ($\bullet$). $^{*}p<.05$, $^{**}p<.01$, $^{***}p<.001$. Margins over each control are in Table~\ref{tab:controls}.}
\label{tab:main-results}
\resizebox{\textwidth}{!}{%
\begin{tabular}{lcccccc}
\toprule
 & & \multicolumn{3}{c}{Measured target} & \multicolumn{2}{c}{Denoised, all} \\
\cmidrule(lr){3-5} \cmidrule(lr){6-7}
Condition & Eval & All & Comprehension & Production & 6P & 24P+CC \\
\midrule
\multicolumn{7}{l}{\textit{Adaptation}: audio layout $\times$ initialization} \\
Dual audio / TRIBE init (ours)\textsuperscript{\dag} & $\bullet$ & $0.187 \pm 0.012$ & $0.172 \pm 0.014$* & $0.132 \pm 0.011$ & $0.123 \pm 0.008$** & $0.092 \pm 0.005$** \\
Dual audio / random init\textsuperscript{\dag} & $\bullet$ & $0.170 \pm 0.014$*** & $0.153 \pm 0.016$*** & $0.110 \pm 0.012$*** & --- & --- \\
Merged audio / TRIBE init\textsuperscript{\dag} & $\bullet$ & $0.182 \pm 0.012$*** & $0.163 \pm 0.014$*** & $0.132 \pm 0.010$*** & $0.117 \pm 0.007$ & $0.086 \pm 0.004$ \\
Merged audio / random init & $\bullet$ & $0.150 \pm 0.012$ & $0.127 \pm 0.014$ & $0.088 \pm 0.010$ & --- & --- \\
Ours, frozen pretrained weights & $\bullet$ & $0.170 \pm 0.012$ & $0.154 \pm 0.014$ & $0.109 \pm 0.010$ & $0.105 \pm 0.008$ & $0.073 \pm 0.004$ \\
Ours, comprehension-mask training\textsuperscript{\ddag} & $\bullet$ & $0.157 \pm 0.012$ & $0.160 \pm 0.014$*** & $0.089 \pm 0.010$ & --- & --- \\
Ours, production-mask training\textsuperscript{\ddag} & $\bullet$ & $0.148 \pm 0.011$ & $0.106 \pm 0.012$ & $0.125 \pm 0.009$* & --- & --- \\
\midrule
\multicolumn{7}{l}{\textit{Generalization across participants and corpora}} \\
Raw TRIBE v2, zero-shot\textsuperscript{\S} & $\bullet$ & $0.021 \pm 0.003$*** & $0.012 \pm 0.006$ & $0.024 \pm 0.003$ & --- & --- \\
Ours, generic participant readout & $\bullet$ & $0.092 \pm 0.007$*** & $0.084 \pm 0.010$ & $0.067 \pm 0.005$ & --- & --- \\
Ours, unseen participants & $\bullet$ & $0.076 \pm 0.006$ & $0.071 \pm 0.010$ & $0.054 \pm 0.005$ & --- & --- \\
Raw TRIBE v2, zero-shot\textsuperscript{\S} & $\triangle$ & $0.018 \pm 0.005$** & $0.022 \pm 0.004$ & $0.016 \pm 0.007$ & --- & --- \\
Ours, zero-shot & $\triangle$ & $0.100 \pm 0.009$*** & $0.089 \pm 0.010$ & $0.082 \pm 0.011$ & --- & --- \\
Rauchbauer-trained, zero-shot & $\bullet$ & $0.053 \pm 0.008$** & $0.057 \pm 0.010$ & $0.038 \pm 0.007$ & --- & --- \\
TRIBE v2 init, Rauchbauer training & $\triangle$ & $0.250 \pm 0.014$ & $0.229 \pm 0.012$ & $0.230 \pm 0.016$ & $0.205 \pm 0.012$ & $0.165 \pm 0.009$ \\
Our init, Rauchbauer training & $\triangle$ & $0.283 \pm 0.015$*** & $0.262 \pm 0.014$ & $0.267 \pm 0.016$ & $0.232 \pm 0.013$*** & $0.178 \pm 0.010$*** \\
Our init, Rauchbauer training & $\bullet$ & $0.166 \pm 0.012$*** & $0.155 \pm 0.015$ & $0.110 \pm 0.010$ & --- & --- \\
\midrule
\multicolumn{7}{l}{\textit{Linear ridge encoders}} \\
Confederate + participant audio (best) & $\bullet$ & $0.162 \pm 0.009$ & $0.130 \pm 0.010$ & $0.107 \pm 0.007$ & $0.093 \pm 0.005$ & $0.065 \pm 0.003$ \\
Text, both audio streams, and video & $\bullet$ & $0.160 \pm 0.009$ & $0.127 \pm 0.009$ & $0.105 \pm 0.007$ & $0.091 \pm 0.005$ & $0.065 \pm 0.003$ \\
\midrule
\multicolumn{7}{l}{\textit{Speaker-state models}: state indicator only, no stimulus information} \\
Linear ridge & $\bullet$ & $0.156 \pm 0.007$ & $0.124 \pm 0.007$ & $0.096 \pm 0.005$ & $0.087 \pm 0.004$ & $0.062 \pm 0.003$ \\
TRIBE & $\bullet$ & $0.178 \pm 0.013$ & $0.163 \pm 0.015$ & $0.119 \pm 0.011$ & $0.111 \pm 0.009$ & $0.078 \pm 0.005$ \\
TRIBE & $\triangle$ & $0.258 \pm 0.015$ & $0.236 \pm 0.014$ & $0.239 \pm 0.016$ & $0.217 \pm 0.013$ & $0.167 \pm 0.011$ \\
\bottomrule
\end{tabular}%
}
\end{table*}

\begin{table}[!tb]
\centering
\caption{Margins over each control: paired participant-level Fisher-$z$ difference (condition $-$ control), on the measured (M) and denoised targets. Silent scans exclude TRs within $\pm2$\,s of the participant's speech; auditory and language are Yeo-17 networks 4 and \{14, 17\} (temporal-parietal and default mode B). Stars: two-sided sign-flip tests, Holm-corrected across all 49 tests in the table.}
\label{tab:controls}
\setlength{\tabcolsep}{1.2pt}
\small
\begin{tabular}{lccc}
\toprule
 & M & 6P & 24P+CC \\
\midrule
\multicolumn{4}{l}{\textit{NeuroEngage: what adaptation updates}} \\
Fine-tuned $-$ frozen weights & $+.018$*** & $+.018$*** & $+.019$*** \\
\midrule
\multicolumn{4}{l}{\textit{NeuroEngage: ridge beyond speaker state}} \\
Ridge: audio $-$ state & $+.006$ & $+.006$ & $+.003$ \\
Ridge: audio $-$ state, nested & $+.006$ & $+.006$ & $+.003$ \\
\midrule
\multicolumn{4}{l}{\textit{NeuroEngage: TRIBE beyond speaker state}} \\
Full $-$ state (separate fit) & $+.009$** & $+.012$*** & $+.014$*** \\
State+stimuli $-$ state, nested & $+.011$*** & $+.014$*** & $+.014$*** \\
\quad silent scans, whole cortex & $+.005$ & $+.006$ & $+.008$ \\
\quad silent scans, auditory & $+.010$ & $+.017$* & $+.016$*** \\
\quad silent scans, language & $+.014$** & $+.017$** & $+.020$** \\
\quad silent auditory, confederate & $+.010$ & $+.010$ & $+.007$ \\
Full $-$ state, unseen particip. & $+.015$*** & --- & --- \\
\midrule
\multicolumn{4}{l}{\textit{Rauchbauer}} \\
State $-$ schedule only, nested & $+.111$*** & $+.091$*** & $+.069$*** \\
State+stimuli $-$ state, nested & $+.023$*** & $+.019$*** & $+.012$*** \\
\quad silent scans, whole cortex & $+.047$** & $+.032$ & $+.021$ \\
\quad silent scans, auditory & $+.073$** & $+.059$** & $+.050$ \\
\quad silent scans, language & $+.049$* & $+.055$** & $+.030$ \\
Our-init training $-$ state & $+.027$*** & $+.017$* & $+.011$* \\
TRIBE-init training $-$ state & $-.009$ & $-.012$** & $-.002$ \\
\bottomrule
\end{tabular}
\end{table}

\subsection{Controls}
\label{sec:controls}

\paragraph{Speaker-state models.} For both ridge and TRIBE we fit a model whose only input is the four-way state indicator, with the same folds, context, and optimization. 
In TRIBE, its $4\!\to\!1152$ projector is randomly initialized, while trunk and readout are loaded pretrained. 
Because state and stimulus models are fitted separately, the stimulus model's margin credits everything its inputs carry that the four-way indicator does not. 
This includes low-level sensory input, such as the loudness of each voice or the confederate's visible movement, as well as linguistic and semantic content. 
The nested models and silent scans (below) narrow this attribution.
Our state model plays the role of the random utterance embeddings of \citet{yamashita2025conversational}, which carry turn timing without content, but it is fit in the same architecture as the stimulus model rather than as a linear control. 
For ridge we also fit a nested linear control closer to \citet{zada2026linguistic}: speaker state and both audio streams in one model (single or per-band penalty), scored against state alone.

The state model is stronger than a four-way label suggests. 
Across TRIBE's 100\,s bidirectional window, the indicator specifies the identity and duration of every production, comprehension, overlap, and silence period and the timing of the transitions before and after each TR, so the model can learn a nonlinear temporal description of turn organization and its hemodynamic consequences. A margin over it is therefore prediction beyond temporally precise interaction structure, not merely beyond whether the participant is speaking or listening.

\paragraph{Nested models.} To compare within one architecture, we add the speaker state to the full stimulus model rather than replacing an input: the state gets its own projector, and a learned linear layer merges it with the text projection in TRIBE's text input position (as for dual audio), so text, both audio streams, and video all keep their pretrained projectors. On both corpora we fit three models in this architecture: \emph{state} (text, audio, and video withheld as zeros), \emph{state+text}, and \emph{state+stimuli} (text, both audio streams, and video). They are trained separately and differ only in which inputs are present, so their differences isolate the added stimuli.

\paragraph{Silent scans.} We score every model on \emph{silent scans}, TRs at which the participant has not spoken within $\pm2$\,s. 
Restricting evaluation to these TRs reduces the contribution of the participant's own articulation, and of the head motion that speaking causes, to both the BOLD signal and the prediction, so a margin over state is more likely to reflect responses to the confederate and the ongoing exchange. 
It does not remove that contribution: hemodynamic and motion effects of nearby speech can outlast the $\pm2$\,s window. 
This is stricter than scoring comprehension timepoints, which we also report: a comprehension TR can lie within seconds of the participant's own speech and still carry its hemodynamic response.

\paragraph{Task schedule.} A model can predict part of the BOLD signal without using its stimulus inputs at all if responses are time-locked to a fixed task schedule. 
Rauchbauer conversations are fixed one-minute blocks, and each block is a single window that starts at block onset, so TRIBE's learned position embedding tells every model how much time has passed since the block began. 
Elapsed time alone can therefore predict onset-locked responses that owe nothing to the speaker state or the stimuli. 
We measure this with a \emph{schedule-only} model, whose inputs are all withheld, and compare it with the nested \emph{state} and \emph{state+stimuli} models, so that accuracy is attributed step by step: task schedule, then speaker state, then stimuli.
NeuroEngage's 10-minute conversations have no repeated block structure, so we expect little schedule effect there. Because NeuroEngage runs span several windows, TRIBE's position embedding encodes position within a window, not time since run onset. We therefore test for run-level temporal structure with a schedule-only ridge, which sees run time directly, and with cross-run BOLD predictability, which needs no model, alongside an empty-input TRIBE model. Cross-run BOLD predictability is assessed by predicting each run's BOLD from the mean of the same participant's other runs, aligned by time since run onset.

\section{Results}

\subsection{Transfer of Passive Pretraining to Live Dialogue}

\paragraph{The adapted model outperforms linear encoders.} Our adapted model predicts held-out conversational BOLD at $r=0.187$, $17\%$ above a ridge encoder given the same four feature streams ($0.160$; $\Delta z$ $+0.028$, 24/26 participants, $p<.001$; Table~\ref{tab:main-results}). The strongest ridge encoder uses the two audio streams alone ($0.162$), and our model beats it by $15\%$ ($p<.001$). On both denoised targets the lead widens, to $35\%$ and $42\%$ over the four-stream ridge (26/26 participants, $p<.001$).

\paragraph{Pretraining drives the gain.} Pretrained initialization adds $0.032$ with merged audio and $0.017$ with dual audio ($p<.001$ on all, comprehension, and production timepoints). Separating the two speakers' audio adds $0.020$ from random initialization but only $0.005$ on a pretrained trunk ($p=.13$). It is reliable during comprehension ($+0.010$, $p<.05$) and, after denoising, on all timepoints ($\Delta z$ $+0.007$ on 6P and $+0.006$ on 24P+CC, $p<.01$).

\paragraph{The shared trunk must be fine-tuned.} Freezing all pretrained weights and training only the readout and audio merge costs $\Delta z=0.018$ for every participant on every target (Table~\ref{tab:controls}), leaving the model below the state-only baseline ($0.170$ vs.\ $0.178$).

\paragraph{Training on all states beats state-specific training.} Scored on the matched state, a model trained on all TRs outperforms one trained on comprehension TRs only ($0.172$ vs.\ $0.160$, $p<.001$) or production TRs only ($0.132$ vs.\ $0.125$, $p=.02$). Masked training keeps only 31\% (comprehension) or 48\% (production) of TRs in the loss, so it also trains on less data. The result therefore shows how to train, not whether the two states share representations.

\paragraph{Participant readouts matter more than architecture.} Read out through the generic participant row, the same weights drop from $0.187$ to $0.092$. For participants never seen in training, the model reaches $0.076$, still well above raw TRIBE v2 zero-shot ($0.021$; 25/26 participants, $p<.001$). Scoring seen participants through the generic row overstates unseen-participant accuracy by $0.016$ ($p=.001$), because the trunk has seen them.

\paragraph{The adapted model transfers to a second corpus.} Raw correlations are not comparable across corpora: the Rauchbauer state model alone reaches $0.258$, against $0.178$ on NeuroEngage, so each corpus is judged against its own state baseline. Zero-shot, our model predicts Rauchbauer at $0.100$, against $0.018$ for raw TRIBE v2. As an initialization, it raises Rauchbauer fine-tuning from $0.250$ to $0.283$ ($p<.001$), and the advantage holds on both denoised targets. Transfer is asymmetric: a Rauchbauer-trained model predicts NeuroEngage at only $0.053$. Fine-tuning on Rauchbauer retains $89\%$ of the original NeuroEngage accuracy through the original readouts ($0.166$ vs.\ $0.187$, $p<.001$).

\begin{table}[!tb]
\centering
\caption{Gain of our model over the speaker-state model by Yeo-17 network (network-average $r$, three seeds): $\Delta z$ and relative gain $(r_{\text{full}}-r_{\text{state}})/r_{\text{state}}$. Sorted by $\Delta z$ on 6P.}
\label{tab:networks}
\setlength{\tabcolsep}{4pt}
\small
\begin{tabular}{lcccc}
\toprule
 & \multicolumn{2}{c}{Measured} & \multicolumn{2}{c}{6P} \\
\cmidrule(lr){2-3}\cmidrule(lr){4-5}
Network & $\Delta z$ & rel. & $\Delta z$ & rel. \\
\midrule
TempPar & .023 & 10.8\% & .026 & 17.4\% \\
VisCent & .013 & 5.7\% & .022 & 14.1\% \\
ContC & .017 & 8.6\% & .018 & 15.2\% \\
VisPeri & .014 & 5.6\% & .018 & 10.0\% \\
DefaultB & .011 & 6.3\% & .015 & 14.1\% \\
DorsAttnA & .009 & 5.1\% & .015 & 13.5\% \\
ContB & .010 & 6.1\% & .014 & 14.4\% \\
ContA & .010 & 6.1\% & .014 & 15.1\% \\
DefaultA & .011 & 5.7\% & .014 & 13.0\% \\
DefaultC & .008 & 4.8\% & .012 & 13.1\% \\
SalVentAttnB & .009 & 4.7\% & .010 & 9.5\% \\
SalVentAttnA & .008 & 4.1\% & .010 & 8.9\% \\
SomMotB & .011 & 4.5\% & .010 & 6.3\% \\
LimbicA & .004 & 3.2\% & .007 & 10.9\% \\
DorsAttnB & .004 & 2.6\% & .007 & 7.9\% \\
SomMotA & .006 & 2.9\% & .007 & 5.8\% \\
LimbicB & .002 & 1.3\% & .003 & 4.1\% \\
\bottomrule
\end{tabular}
\end{table}

\begin{figure*}[t]
    \centering
    \includegraphics[width=\linewidth]{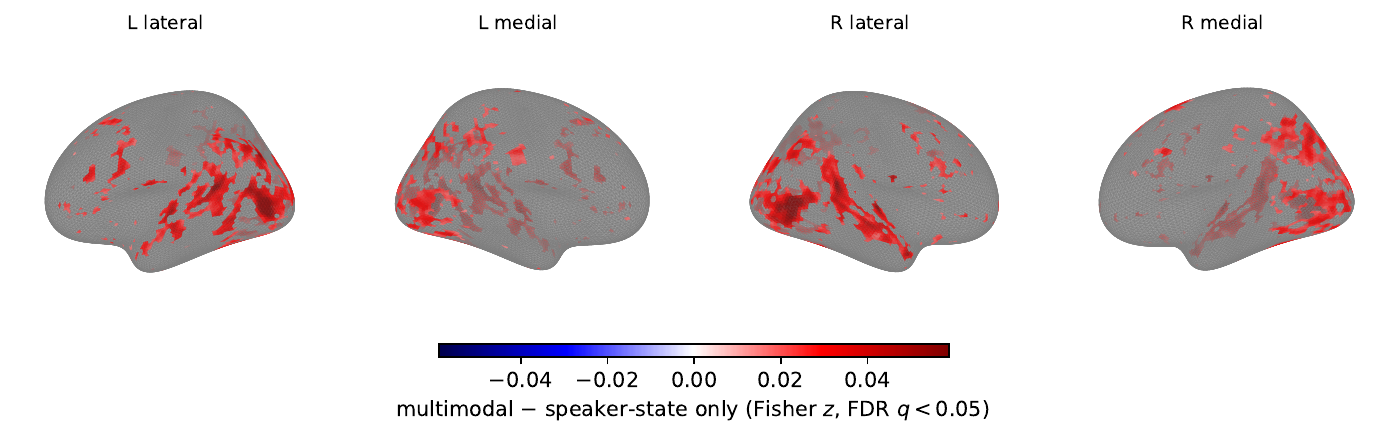}
    \caption{Vertexwise gain of our model over its speaker-state model on the 6P target (participant-level Fisher-$z$ difference, three seeds pooled, $n=26$). Colored vertices survive a two-sided $t$-test with Benjamini--Hochberg FDR at $q<0.05$: 29.2\% of tested cortex favors our model and 0.02\% the state model. Extent varies from 9\% to 30\% across single seeds; the network profile does not.}
    \label{fig:gain}
\end{figure*}

\subsection{A Nonlinear Speaker-State Baseline}

\paragraph{Speaker state alone beats every ridge encoder.} A four-way speaker-state indicator alone reaches $r=0.156$ in ridge and $0.178$ in TRIBE. The TRIBE state model outperforms every standard 9\,s ridge encoder, including the best audio model ($\Delta z$ $+0.017$, $p=.002$) and the four-stream model ($p<.001$). Of our model's $0.025$ margin over the best ridge encoder, $0.016$, about two-thirds, is reached by speaker state alone.

\paragraph{The advantage is not a matter of context length.} Given TRIBE's 100\,s context, the ridge state model improves only slightly and not reliably ($0.169$, $p=.19$), and it stays below the TRIBE state model on every target ($\Delta z$ $+0.010$, 21/26 participants, $p=.003$). Our full model also beats every 100\,s ridge encoder ($\Delta z$ $+0.019$ to $+0.044$, $p<.001$).

\paragraph{Linear text effects are present but do not improve prediction.} We repeated both precedents' controls with ridge and speaker-split text. Following \citet{zada2026linguistic}, we regress speaking, listening, and overlap out of BOLD in each run: text then predicts the remaining signal in every participant ($\bar z = 0.042$, 26/26). Following \citet{yamashita2025conversational}, we fit a speaker-state model first and then fit text to what it leaves unexplained. Text again predicts this signal in every participant, and most of the effect survives a 100\,s state model ($\bar z = 0.031$, vs.\ $0.044$ after their 2--7\,s window). But in a nested fit on the turn-regressed BOLD, with our state indicator in place of the task and acoustic bands of \citet{zada2026linguistic}, adding text to the 100\,s state model lowers held-out accuracy ($\Delta z$ $-0.019$, 0/26 participants improve, $p<.001$). Both procedures find a text effect that does not hold up as a gain in prediction.

\paragraph{Speaker state adds beyond the task schedule.} NeuroEngage's 10-minute runs leave little temporal structure to exploit: an empty-input model scores $r=0.007$, and the schedule-only ridge and cross-run BOLD predictability are equivalent to zero within $\pm0.02$ in $z$. On Rauchbauer the task schedule is a strong predictor, as expected from its fixed one-minute blocks: a schedule-only model, with every input withheld, reaches $0.143$, over half of the nested state model's $0.249$. Speaker state adds a large, reliable amount beyond the schedule ($\Delta z$ $+0.111$; Table~\ref{tab:controls}).

\subsection{Stimulus Gains Beyond Speaker State}

\paragraph{Stimuli add beyond speaker state on both corpora.} In TRIBE, unlike ridge, stimulus features add reliably beyond speaker state in every NeuroEngage design we tested (Table~\ref{tab:controls}): against the separately fitted state model ($\Delta z$ $+0.009$, 23/26 participants), within one nested architecture ($+0.011$), and on unseen participants ($+0.015$, 22/26). Denoising widens these margins ($+0.012$ on 6P, $+0.014$ on 24P+CC, 25/26) even as absolute accuracy falls by a third to a half. On Rauchbauer, stimuli add on every target in the nested models ($\Delta z$ $+0.023$, $+0.019$, $+0.012$). These nested models are initialized from raw TRIBE v2, so the gain is not unique to our initialization.

\paragraph{Outside the participant's speech, the gain is regional.} Silent scans reduce the contribution of the participant's articulation and speech-locked head motion. On NeuroEngage, stimulus features then add reliably in auditory cortex (both denoised targets) and the language network (all three targets), but not across the whole cortex. On Rauchbauer, the gain is reliable across the whole cortex only on the measured target, but it is larger in auditory cortex ($+0.073$ and $+0.059$ on the measured and 6P targets) and language regions ($+0.049$ and $+0.055$). On both corpora, text alone adds nothing beyond state (on Rauchbauer $-0.002$ to $-0.005$); the gain appears only once audio and video are added. On NeuroEngage, the confederate's stream alone (words, audio, and video) tends to add beyond state in auditory cortex while the participant is silent ($\Delta z$ $+0.010$ on the measured and 6P targets, $+0.007$ on 24P+CC), but this does not survive correction ($p_{\text{Holm}}\ge.08$; Table~\ref{tab:controls}), so we cannot attribute the silent-scan gain to the partner's speech specifically. Neither speaker's words alone are reliable across targets in auditory cortex or across the whole cortex.

\paragraph{Where the gain lies.} Figure~\ref{fig:gain} maps the NeuroEngage gain on the 6P target over a functional network parcellation \cite{yeo2011organization}. It is positive in all 17 networks, and every network improves for at least 16 of 26 participants (Table~\ref{tab:networks}). The gain is largest in the temporal-parietal network, central visual, control C, and peripheral visual; relative to the state model's accuracy, the temporal-parietal and control networks lead. The network profile is stable across targets ($r=0.94$ with the measured map) and seeds, but the extent of the FDR-significant map is not (9\% to 30\% of cortex across single seeds), so we interpret only its location.

\paragraph{Beating a separately fitted state model takes adaptation.} In separately fitted single-seed comparisons on Rauchbauer, only fine-tuning from our initialization beats the state model; from raw TRIBE v2 the margin is at or below zero on every target. Zero-shot, the gain does not hold: our model's $0.100$ stays far below the state model.

\section{Discussion}

\paragraph{Passive pretraining carries over to dialogue.} Passive pretraining supplies most of the accuracy in conversation: the representations learned from films and narratives carry over to live dialogue once the shared trunk is fine-tuned, and they help on a second corpus in another language and task. Transfer is asymmetric, however: a model trained on Rauchbauer, with about 12 minutes per participant, predicts NeuroEngage at only $0.053$. Separating the two speakers' audio is a small change on top of pretraining. It matters most during comprehension, when the partner is speaking, and from random initialization it is worth as much as $0.020$; with a pretrained trunk most of this benefit disappears, which suggests that the information is already recoverable from mixed audio. Whether larger effects need more data per participant (here about 30 minutes) or speaker-aware pretraining remains open.

\paragraph{Turn structure is the baseline to beat.} On NeuroEngage, speaker state alone beats every linear multimodal encoder: the TRIBE state model outperforms ridge at the standard window and at TRIBE's own 100\,s context. Most of what separates a foundation model from ridge in conversation is therefore turn structure, and model-family comparisons should be reported against state baselines rather than against each other. The state model is not a weak control: over a 100\,s window it encodes the identity, duration, and transitions of every turn, so a margin over it is prediction beyond temporally precise interaction structure, not merely beyond who is speaking. A nested control applied to ridge finds no reliable stimulus gain beyond state, so a linear state-matched comparison would have missed the stimulus contribution the nonlinear model detects.

\paragraph{Block designs add a schedule baseline.} On Rauchbauer, a model with every input withheld reaches over half of the state model's accuracy from time since block onset alone. This is a property of the experimental design, not of the conversation: with fixed-length blocks, elapsed time is informative to any model that can read it. Wherever runs follow a fixed task schedule, a schedule-only model belongs alongside the state model.

\paragraph{Stimuli add a modest but reliable gain.} Against speaker-state baselines, the adapted model predicts more in every NeuroEngage design, but the gain is modest ($\Delta z\approx0.01$), and its strictest form, outside the participant's speech, is regional. Rauchbauer shows the same pattern in the nested models: a reliable gain over state on all timepoints, regional on silent scans, and none from text alone. These margins are comparisons between fitted models, not a decomposition of variance. They credit stimuli with all information absent from the state input, including low-level visual and acoustic variance, so we draw no conclusions about which modality carries the gain.

\paragraph{The gain extends beyond sensory cortex.} The gain over speaker state is positive in every network and largest in the temporal-parietal network, which covers the superior temporal sulcus and temporo-parietal junction, followed by central visual, control C, and peripheral visual; relative to the state model's own accuracy, the temporal-parietal and control networks lead (Figure~\ref{fig:gain}, Table~\ref{tab:networks}). Gains in visual and temporo-parietal cortex are expected, since the state model never sees the partner or hears what is said. The gains in the control and default-mode networks are smaller but less expected: these networks are implicated in tracking a partner's perspective and the course of an exchange \cite{schilbach2013toward,redcay2019using}, and in conversation, speaking recruits medial prefrontal and superior frontal regions associated with theory of mind more than listening does \cite{arvidsson2024conversational}. A model that knows only who is speaking and when misses this variance, which suggests that activity in these networks is associated with multimodal conversational dynamics beyond what speaker-state timing captures. Because text alone adds nothing beyond state, we do not attribute it to linguistic content specifically. The map's extent varies with the seed, so this is a statement about which networks gain most, not about the boundaries of significant cortex.

\paragraph{Motion is unlikely to explain the gain.} If head motion drove the stimulus gain, removing motion from the target should shrink it. Instead, on NeuroEngage, stronger denoising lowers accuracy but widens the TRIBE margins over state. On Rauchbauer the margins shrink under 24P+CC but remain positive from our initialization and in the nested models. No denoising target is definitive, however. Denoising removes motion linearly, the assumption we avoid for speaker state, so nonlinear motion effects such as spin history can survive in the target, and a nonlinear model could exploit them. Speech-related motion can also leave residuals that FD censoring does not capture, and the regressors can remove neural responses that are time-locked to the participant's speech. Neither denoised target removes physiological noise directly: no cardiac or respiratory recordings were used, and we apply neither ICA-based motion removal nor global signal regression. This is why the silent-scan results, which are scored away from the participant's speech, carry the strictest claim, and why we report all three targets.

\paragraph{Limitations.} Both corpora are small per participant, use a confederate with one-way video, and differ in run length and turn density together, so we cannot attribute their different state baselines to either. In the separately fitted comparison, the state input enters through a randomly initialized linear projector, while every stimulus modality enters through a pretrained one. The nested models control for this imbalance: they share one architecture and initialization and differ only in which inputs are present, and the stimulus margin holds there. Finally, spontaneous conversation provides no repeated stimuli for a noise ceiling, so we cannot say how much explainable variance our models leave unexplained.

\section{Conclusion}
A brain model trained only on people watching and listening can be adapted to people talking. Adapted to unscripted conversation, TRIBE v2 predicts whole-brain BOLD better than linear encoders and transfers to a second corpus in another language and task. Much of what makes conversational fMRI predictable is turn structure: who is speaking, and when, already outperforms every linear multimodal encoder. Yet the stimuli themselves, what is said, heard, and seen, still add reliable predictive power beyond it, in auditory and language regions even while the participant is silent, and, across the whole brain, most strongly in temporal-parietal and visual networks.

These results open three directions. The first is motion-aware modeling. Speaking moves the head, so motion is both a confound and a marker of articulation. Conventional denoising, ours included, decides in advance which components of the signal are noise and regresses them out linearly, which can remove speech-locked neural signal along with artifact. Motion measured independently of the images, for example by optical tracking, would not leak the target and could enter the model as an input. More broadly, a multimodal model could represent neural, motion-related, and physiological contributions to BOLD jointly, instead of removing nuisance signals before modeling.

The second is interaction-aware pretraining. TRIBE v2 was pretrained on viewers and listeners who never take a turn themselves; pretraining on conversational data, with speaker state as a native input, may shift the balance between turn structure and stimulus content.

The third is richer partners. Both corpora include human--robot conversations, and a model that predicts the brain beyond turn-taking can ask how responses change when the partner is an artificial agent, and, with two-way video or two scanned partners, how each brain tracks the other. Whatever the architecture, conversational encoding models should be evaluated against turn-structure baselines, so that what they credit to the stimuli is not turn-taking.

\section*{Code and Data Availability}
Code, configuration files, per-run scores for every condition, the scripts that produce every table and
figure, and a supplement with the full procedures and supporting analyses are available at \url{https://github.com/ricardocsantana/dialog2brain}. NeuroEngage and Rauchbauer are
available from their original publications \cite{torubarova2025neuroengage,rauchbauer2020multimodal}.

\section*{Acknowledgments}
This work was partially supported by the Wallenberg AI, Autonomous Systems and Software Program (WASP)
funded by the Knut and Alice Wallenberg Foundation, and by Digital Futures.
The computations and data handling were enabled by resources provided by the National Academic
Infrastructure for Supercomputing in Sweden (NAISS) on Arrhenius (project NAISS 2026/4-1188), partially
funded by the Swedish Research Council through grant agreement no.\ 2022-06725.
Computational resources were also provided on the Berzelius system funded by the Knut and Alice Wallenberg
Foundation and operated by NAISS at the National Supercomputer Centre (project Berzelius 2026-153).

\bibliographystyle{named}
\bibliography{aaai2027}

\end{document}